\documentclass{article}
\usepackage[T1]{fontenc}
\usepackage{iclr2027_conference,times}
\usepackage{amsmath,amssymb}
\usepackage{graphicx,booktabs,array}
\usepackage{hyperref}
\usepackage{placeins}
\usepackage{multirow}
\usepackage{subcaption}
\hypersetup{colorlinks=true,linkcolor=blue,citecolor=blue,urlcolor=blue}
\newcommand{\sg}{\operatorname{sg}}
\newcommand{\E}{\mathbb E}
\title{FieldDrive: Field-Guided One-Step\\
Trajectory Generation and Reward\\
Optimization for Autonomous Driving}
\iclrfinalcopy
\author{%
  Yiming Hu$^{1,2,3}$, Xueyi Liu$^{1,2}$, Junli Wang$^{1,2}$,
  Yiqing Zhang$^{3}$, Zichong Gu$^{3}$, Wei Du$^{3}$,\\
  \textbf{Xun Yang$^{3}$, Dong Pan$^{3}$, Ningyu Che$^{3}$\thanks{Project Leader.}\hphantom{$^{*}$},
  Jie Ling$^{3}$, Qiankun Yu$^{3}$, Qichao Zhang$^{1,2}$\thanks{Corresponding author.}}\\
  $^{1}$The State Key Laboratory of Multimodal Artificial Intelligence Systems,\\
  \hphantom{$^{1}$}Institute of Automation, CAS\\
  $^{2}$School of Artificial Intelligence, UCAS\\
  $^{3}$Guangzhou Zaofu Intelligent Technology Co., Ltd.%
}
\begin{document}
\pagestyle{plain}
\maketitle
\begin{abstract}
Generative models have been introduced as trajectory decoders for autonomous driving to model the conditional multimodal distribution of reasonable driving behaviors in complex traffic scenes. However, existing generative decoders typically rely on multiple denoising or flow-integration steps, resulting in high inference overhead. Meanwhile, existing reinforcement learning methods are mainly designed around multi-step generation chains and are structurally mismatched with one-step generators. Combining one-step multimodal trajectory decoding with the optimization capability of reinforcement learning remains a central challenge in generative autonomous driving planning. To address this challenge, we propose FieldDrive, a Drift-based one-step trajectory decoder with a corresponding reinforcement learning method. We cluster a trajectory vocabulary and select high-scoring trajectories to construct a feasible trajectory distribution, which guides the generated trajectory distribution by the Drift Field Vector. We train a critic network to provide a Reward Field Vector that directs the model toward high-reward regions. Theoretically, we show that the Drift Field Vector and Reward Field Vector share a common origin: both arise as optimization directions of distributional energy function. Through a two-stage training paradigm, the model explores different distributions of reasonable trajectories and progressively converges to high-reward regions through reinforcement learning, while enabling efficient decoding with a single forward pass at inference time. Experiments on NAVSIM v1 and v2 demonstrate that FieldDrive enables efficient and high-quality trajectory decoding.
\end{abstract}

\section{Introduction}
End-to-end autonomous driving aims to generate future ego trajectories from sensor observations, navigation commands, and ego state within a unified learning framework. Planning-oriented joint modeling integrates perception and prediction with planning so that upstream representations are learned for the driving objective~\citep{hu2023planning}. Complex traffic scenes often allow multiple reasonable driving behaviors, and the same scene may correspond to different speed choices, maneuver choices, and local avoidance behaviors. The planning model therefore needs to sufficiently explore the feasible trajectory space and finally produce a trajectory that best satisfies the planning objective \citep{liao2025diffusiondrive,xing2025goalflow,zheng2026planagent}.

\begin{figure}[t]
    \centering
    \begin{subfigure}[b]{0.43\linewidth}
        \centering
        \includegraphics[width=\linewidth,height=5cm,keepaspectratio]{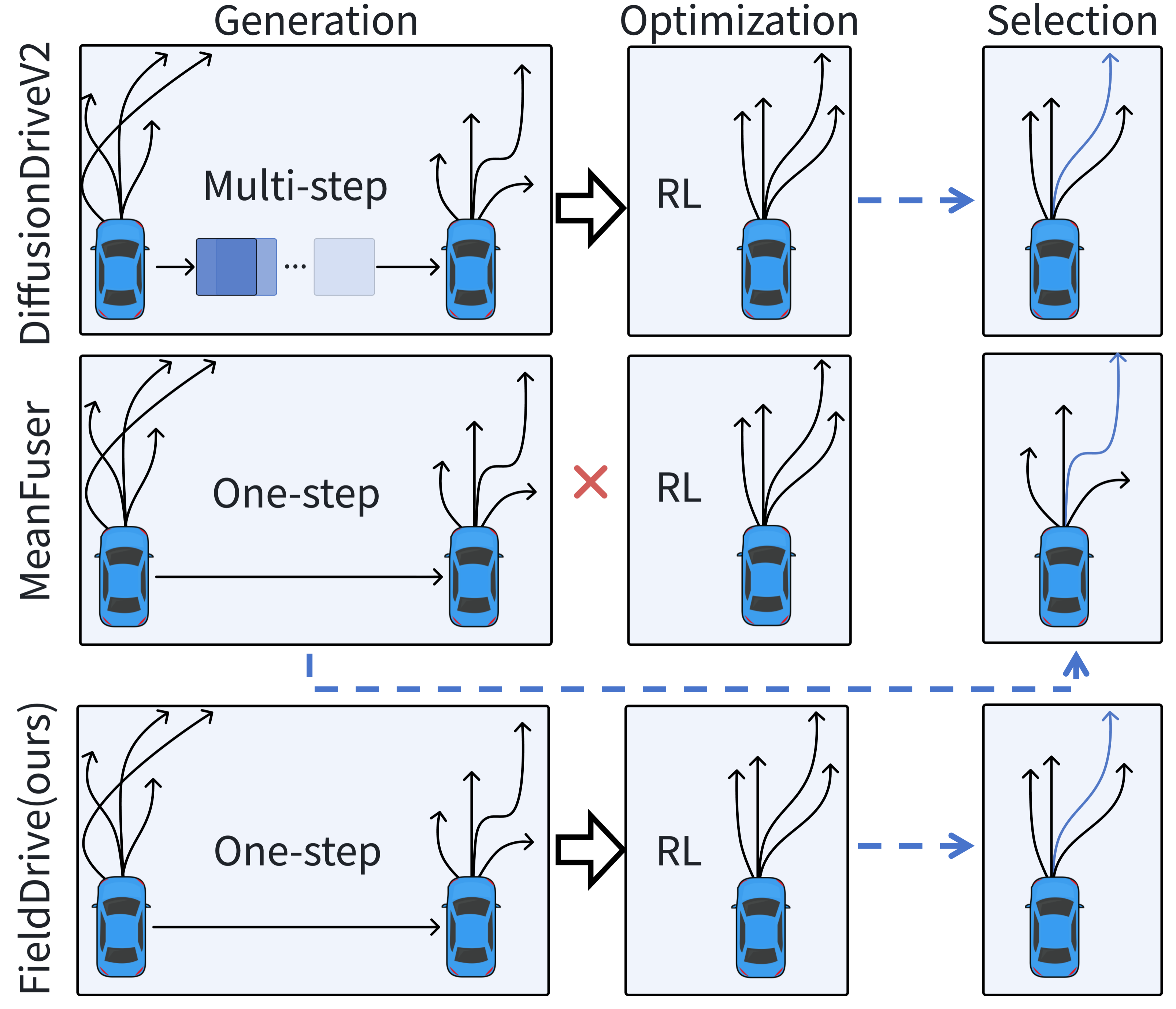}
        \captionsetup{width=\linewidth}
        \caption{Trajectory generation}
        \label{fig:intro-multistep}
    \end{subfigure}
    \hfill
    \begin{subfigure}[b]{0.54\linewidth}
        \centering
        \includegraphics[width=\linewidth,height=5cm,keepaspectratio]{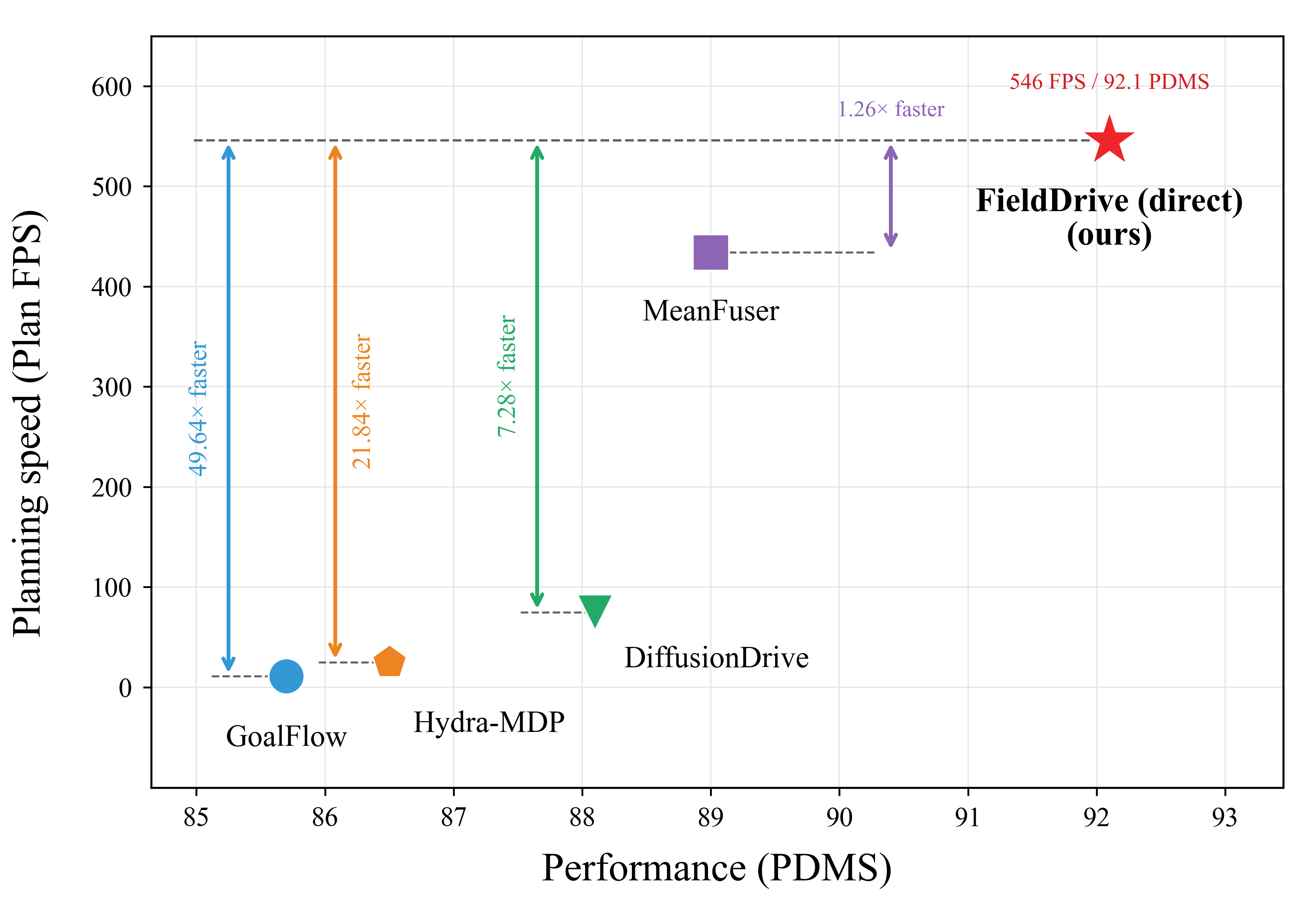}
        \captionsetup{width=\linewidth}
        \caption{Planning speed}
        \label{fig:decoder-speed}
    \end{subfigure}
    \caption{Diffusion/FlowMatching require multiple inference steps to transform noise into a trajectory, while one-step denoising lacks a corresponding reinforcement-learning method. FieldDrive fills this gap and enables efficient and high-quality trajectory decoding.}
    \label{fig:intro}
\end{figure}

Recent studies have introduced generative models as trajectory decoders for autonomous driving to learn scene-conditioned distributions of feasible trajectories. These methods mainly follow two paradigms: (1) diffusion-based planners, which iteratively transform an initial noise sample into a trajectory through conditional denoising \citep{liao2025diffusiondrive,zheng2025diffusion}; and (2) flow-matching planners, which learn a continuous vector field that transports noise toward the trajectory distribution under scene or goal conditions \citep{xing2025goalflow,trivedi2026adaptive}. Owing to their ability to model trajectory distributions, generative models can adequately represent multiple feasible driving modes.

Recent studies have explored improving the efficiency and optimization capability of generative trajectory decoders.  DiffusionDriveV2~\citep{zou2025diffusiondrivev2} incorporates reinforcement learning into the generative planning process, further shifting generated trajectories toward high-reward regions. MeanFuser~\citep{wang2026meanfuser} introduces one-step denoising into autonomous driving and substantially accelerates trajectory decoding. Nevertheless, diffusion-based planners inherently require multiple denoising steps because their generation process is implemented as an iterative reverse process. One-step flow-based methods such as MeanFlow~\citep{geng2025mean} improve decoding efficiency, but their deterministic formulation does not explicitly expose the Markovian transition structure or stochastic differential process underlying multi-step generative models. Consequently, they do not directly provide the action probabilities required by policy-gradient methods such as GRPO~\citep{shao2024deepseekmath} and PPO~\citep{schulman2017proximal}. This creates a fundamental gap between fast one-step decoding and reinforcement-learning method.

Recently, Drift \citep{deng2026generative} was proposed to formulate generation directly as a distribution-matching process. Drift enables one-step generation while naturally supporting reward guided optimization. Motivated by these properties, we proposed \textbf{FieldDrive}, a drift style autonomous driving planning model and its corresponding RL method. We first apply Drift to end-to-end trajectory decoding. Specifically, we cluster trajectory candidates into a trajectory vocabulary and select high-scoring trajectories under each scene condition to construct a scene-conditioned feasible trajectory distribution. The Drift Field Vector combines attraction toward positive samples with repulsion from generated samples to pull the generated trajectory distribution toward the feasible region. We then analyze the theoretical origin of Drift Field Vector and propose the Reward Field Vector as the trajectory distribution optimization direction. From the perspective of distributional energy functions, the Drift Field Vector can be interpreted as the normalized direction that reduces the maximum mean discrepancy between distributions, whereas the Reward Field Vector corresponds to the direction that increases the expected reward of the generated distribution. Based on this interpretation, we design an actor--critic architecture to estimate the Reward Field Vector and a two-stage training paradigm that first enables the model to explore feasible trajectories and then drives it toward high-reward regions.

We evaluate FieldDrive on the NAVSIM v1 and v2 benchmarks, where it achieves state-of-the-art performance in both direct-decoding and scorer-assisted settings. FieldDrive achieves a PDMS of 92.1 on NAVSIM v1 and an EPDMS of 89.7 on NAVSIM v2. Meanwhile, it directly generates a single final trajectory at a decoding speed of 546 FPS on a single NVIDIA H20 GPU. These results demonstrate that FieldDrive can simultaneously maintain high-quality trajectory planning and efficient one-step inference, validating the effectiveness of our method.

Our main contributions are as follows:
\begin{enumerate}
\item \textbf{Drift-based one-step trajectory decoding.} We introduce the Drift one-step generative model into end-to-end autonomous driving, enabling efficient trajectory decoding with a single forward pass. By supervising the generator with multiple high-quality positive trajectories, the model learns to explore a diverse distribution of feasible driving behaviors, providing the exploration basis for subsequent reward-guided optimization.
\item \textbf{Field-guided reinforcement learning for Drift.}
We establish a unified energy-field view of distribution matching and reward optimization. Based on this view, we derive a Reward Field Vector from the critic's trajectory gradient and combine it with the Drift Field Vector in a two-stage actor-critic training framework. This reinforcement learning procedure further concentrates the explored trajectory distribution in high-reward region without relying on the multi-step likelihood structure.
\item \textbf{Efficient direct trajectory planning.} FieldDrive achieves a PDMS of 92.1 on NAVSIM v1 and an EPDMS of 89.7 on NAVSIM v2 at high planning speeds. These results demonstrate that FieldDrive effectively combines the exploration capability of generative models with the optimization capability of reinforcement learning, enabling efficient direct trajectory planning.
\end{enumerate}

\section{Related Work}

\subsection{Generative Autonomous Driving Planning}

Generative models have attracted substantial attention because they can fit diverse distributions of plausible outcomes rather than produce a single deterministic prediction. Diffusion models formulate generation as a progressive denoising process \citep{ho2020denoising,song2021denoising,song2021scorebased}, whereas flow-matching methods learn a vector field whose integration transports samples from an initial noise distribution to the target distribution \citep{lipman2023flow,liu2023flow}. These modeling paradigms have been increasingly applied to autonomous driving. Diffusion Policy adapts generative modeling to conditional action generation \citep{chi2025diffusion}, and DiffusionDrive and Diffusion Planner extend diffusion-based generation to end-to-end trajectory prediction using truncated diffusion, multimodal anchors, and flexible guidance \citep{liao2025diffusiondrive,zheng2025diffusion}. GoalFlow applies goal-conditioned flow matching to multimodal driving trajectories, while Adaptive Time Step Flow Matching and MeanFuser improve the speed--quality trade-off through adaptive or one-step generation \citep{xing2025goalflow,trivedi2026adaptive,wang2026meanfuser}. DreamerAD uses flow matching to predict driving actions and imagines future scenes in latent space to evaluate candidate trajectories during training \citep{yang2026dreamerad}. Nevertheless, one-step flow decoders remain deterministic endpoint maps and do not expose the stochastic transition structure required by many policy-gradient methods. Drift instead evolves the pushforward distribution during training toward a target distribution and naturally supports one-step inference \citep{deng2026generative}; this distribution-level field provides a direct basis for reward-guided optimization, motivating our FieldDrive formulation.

\subsection{Reinforcement Learning for Generative Models}

Existing reinforcement-learning methods for generative models mainly derive policy updates from intermediate sampling processes. DDPO models diffusion denoising as a Markov decision process and applies PPO-style updates to the product of per-step transition probabilities, an idea further explored for diffusion action policies by DPPO and for autonomous driving by Gen-Drive and DiffusionDriveV2 \citep{black2024training,ren2025diffusion,huang2025gen,zou2025diffusiondrivev2}. For flow models, Flow-GRPO converts the deterministic ODE into a marginal-preserving SDE and then applies GRPO \citep{liu2025flow,shao2024deepseekmath}, which still requires a multi-step rollout and transition accounting. DiffusionNFT avoids reverse-chain likelihood estimation by contrasting positive and negative generations through a forward flow-matching objective \citep{zheng2026diffusionnft}, while DIPOLE constructs reward-maximizing and reward-minimizing diffusion policies and combines their scores to control policy improvement \citep{liang2026dichotomous}. These approaches either explicitly model a Markov chain or SDE, or rely on structural properties of multi-step diffusion/flow distributions and paired positive--negative policies. Developing effective reinforcement-learning methods for one-step denoising models remains an open problem.

\section{Preliminaries}
\subsection{Problem Definition}
Given camera observations $I_{\mathrm{cam}}$, navigation commands $L_{\mathrm{nav}}$, and ego state $S_{\mathrm{ego}}$ at the current time, an end-to-end planner must output a trajectory $\tau=\{(x_t,y_t,\theta_t)\}_{t=1}^H$ over $H$ future time steps, where $(x_t,y_t)$ and $\theta_t$ denote position and heading in the current ego coordinate frame, respectively. $I_{\mathrm{cam}}$ contains images from four cameras facing front, rear, left, and right; $L_{\mathrm{nav}}$ is the navigation-command encoding; and $S_{\mathrm{ego}}$ contains the ego vehicle's position, velocity, and acceleration.

We use a pretrained visual encoder to extract scene features from camera observations \citep{oquab2024dinov2}, and encode the navigation command and ego state into a condition token:
\begin{equation}
F_{\mathrm{scene}}=\operatorname{Enc}_{\mathrm{cam}}(I_{\mathrm{cam}}),\qquad
 e_{\mathrm{ego}}=\operatorname{Linear}_{\mathrm{ego}}([S_{\mathrm{ego}};L_{\mathrm{nav}}]).
\label{eq:scene}
\end{equation}
Here, $F_{\mathrm{scene}}$ consists of 64 scene registers. Let $c=(F_{\mathrm{scene}},e_{\mathrm{ego}})$ denote the planning condition. The components of $z$ are independently sampled from the standard normal distribution. The conditional generator directly maps initial noise $z$ to the final trajectory represented by $(x,y,\theta)$ at each future time step:
\begin{equation}
z\sim p_z=\mathcal N(0,1),\qquad
\tau=G_\theta(c,z)=\left\{(x_t,y_t,\theta_t)\right\}_{t=1}^H.
\label{eq:generator}
\end{equation}

\subsection{Drift One-Step Generative Models}
Drift uses training-time sample interactions to move the generated distribution toward a reference distribution, incorporating distribution evolution into generator parameter updates so that inference produces a sample with a single forward pass \citep{deng2026generative}. For notational simplicity, we fix the condition $c$ in this subsection and denote the current generated distribution by $Q$ and the reference distribution by $P$. Reference samples $y\sim P$ provide attraction, while generated samples $u'\sim Q$ provide repulsion. A basic Drift construction defines the Drift field vector through kernel-weighted mean displacements:
\begin{equation}
V_D(u;P,Q)=
\frac{\E_{y\sim P}[k(u,y)(y-u)]}{Z_P(u)}
-\frac{\E_{u'\sim Q}[k(u,u')(u'-u)]}{Z_Q(u)}.
\label{eq:drift-basic}
\end{equation}
Here, $k$ is a positive-valued similarity kernel, and $Z_P$ and $Z_Q$ normalize the kernel weights of reference and generated samples, respectively. The first term draws generated samples toward the reference distribution, while the second provides repulsion between generated samples. When $P=Q$, the two terms cancel, giving $V_D(u;P,P)=0$, which corresponds to field equilibrium at distribution matching. In practice, sample sets estimate this direction, potentially using multiple kernel scales and affinity normalization between samples. Thus, the field vector adjusts the distribution during training; directly outputs result in a 1-NFE paradigm during inference.

\section{Method}
In this section, we take the perspective of energy-induced field vectors and derive the Drift Field Vector from a Gaussian-kernel MMD energy, explaining its origin and rationale. Following the same approach, we derive a Reward Field Vector from a reward potential to enable reinforcement learning compatible with Drift. By constructing multiple positive samples and designing a critic network, we obtain the Drift Field Vector and Reward Field Vector directly in trajectory space to guide generated trajectory updates. Two-stage training enables the model to explore feasible trajectories conditioned on a scene and converge to high-scoring region.

\subsection{Generator Optimization Guided by Distribution Energy Functions}
For a fixed scene condition $c$, let $Q_\theta(\cdot\mid c)$ denote the conditional trajectory distribution induced by the generator. We optimize a distributional energy $\mathcal E(Q)$ through its first variation: the induced field vector is $V_{\mathcal E}(x)=-\nabla_x\,\delta\mathcal E/\delta Q(x)$, which transports generated samples toward lower energy. The Drift field therefore guides the generated distribution toward the reference distribution.

\textbf{Lemma 1.}
Let $P$ and $Q$ be probability distributions on the trajectory space, and
define the distributional energy by the half-squared Gaussian-kernel MMD~\citep{gretton2012kernel}:
\begin{equation}
\mathcal{E}_{\mathrm{MMD}}(Q)
=
\frac{1}{2}\mathbb{E}_{x,x'\sim Q}
\left[k_\sigma(x,x')\right]
+
\frac{1}{2}\mathbb{E}_{y,y'\sim P}
\left[k_\sigma(y,y')\right]
-
\mathbb{E}_{x\sim Q,y\sim P}
\left[k_\sigma(x,y)\right],
\end{equation}
where $k_\sigma(x,y)=\exp(-\|x-y\|_2^2/(2\sigma^2))$. The induced field is
\begin{equation}
V_{\mathrm{MMD}}(x)
=
\frac{1}{\sigma^2}
\left\{
\mathbb{E}_{y\sim P}
\left[k_\sigma(x,y)(y-x)\right]
-
\mathbb{E}_{x'\sim Q}
\left[k_\sigma(x,x')(x'-x)\right]
\right\}.
\end{equation}
This vector consists of an attraction term induced by positive samples and
a repulsion term induced by generated samples. It therefore provides the
unnormalized counterpart of the Drift Field Vector used in practice.  For $x=G_\theta(c,z)$, the parameter gradient satisfies
\begin{equation}
\nabla_\theta\mathcal E_{\mathrm{MMD}}(Q_\theta)
=-\E_z[J_\theta(c,z)^{\mathsf T}V_{\mathrm{MMD}}(x)].
\label{eq:mmd-param}
\end{equation}
Following this approach, treating a distributional reward function as an energy function naturally yields a corresponding reward field vector. The proof is provided in {Appendix~\ref{app:lemma1}}.

\textbf{Lemma 2.} For a fixed differentiable reward function $R_\phi$, define the negative expected reward energy as
\begin{equation}
\mathcal E_R(Q)=-\E_{x\sim Q}R_\phi(x).
\label{eq:reward-energy}
\end{equation}
Its field vector is
\begin{equation}
V_R(x)=\nabla_xR_\phi(x).
\label{eq:reward-vector}
\end{equation}
The proof is provided in {Appendix~\ref{app:lemma2}}. Thus, the reward function's gradient with respect to its input trajectory can serve as a reward-improvement direction for the trajectory distribution.

\textbf{Lemma 3.} For $x=G_\theta(c,z)$, an energy functional $\mathcal E(Q)$, and its corresponding field vector $V(x)$, construct the loss function $\mathcal L_{\mathrm{vec}}(\theta)$ as follows:
\begin{equation}
\mathcal L_{\mathrm{vec}}(\theta)
=\frac12\E_{x\sim G_\theta(c,z)}
\left\|x-\sg[x+\eta V(x)]\right\|_2^2.
\label{eq:vec-loss}
\end{equation}
After stopping gradients through the entire target, the gradient of this loss with respect to the network parameters $\theta$ has the same direction as the parameter gradient of the energy function $\mathcal E(Q)$:
\begin{equation}
\nabla_\theta\mathcal L_{\mathrm{vec}}
=-\eta\E_{x\sim G_\theta(c,z)}
\left[J_\theta(c,z)^{\mathsf T}V(x)\right]
=\eta\nabla_\theta\mathcal E(Q_\theta).
\label{eq:vec-gradient}
\end{equation}
The proof is provided in {Appendix~\ref{app:lemma3}}. Thus, in practical training, we can optimize the trajectory decoder by constructing field vectors and computing $\mathcal L_{\mathrm{vec}}(\theta)$.

\subsection{Constructing Field Vectors}
We cluster expert trajectories from the training set to obtain a vocabulary $\mathcal B=\{y_j\}_{j=1}^{4096}$ containing 4096 representative trajectories. For each training scene $c$, a planning evaluator computes the PDMS of vocabulary trajectories; we select 32 high-PDMS vocabulary trajectories in the expert trajectory's neighborhood and add the scene's ground-truth expert trajectory $y_{\mathrm{GT}}$. These 33 trajectories receive equal weights to form an empirical scene-conditioned positive-sample distribution. The vocabulary supplies candidate reasonable driving behaviors in the expert neighborhood, scene-based scoring filters trajectories suitable for the current environment, and GT preserves human expert behavior. Given the current positive-sample set $Y=\{y_j\}_{j=1}^M$ and generated-sample set $X=\{x_\ell\}_{\ell=1}^N$, where $x_\ell=G_\theta(c,z_\ell)$, we follow the Drift formulation \citep{deng2026generative}. Let $k_h$ denote the unnormalized kernel at scale $h$, and let $Z_i^{+,h}$ and $Z_i^{-,h}$ denote the corresponding positive- and generated-sample normalization factors defined in {Appendix~\ref{app:normalized}}. The Drift Field Vector for generated trajectory $i$ is
\begin{equation}
\widehat V_{D,i}=\sum_{h\in\mathcal H}\left[
\frac{1}{Z_i^{+,h}}\frac{1}{M}\sum_{j=1}^{M}k_h(x_i,y_j)(y_j-x_i)
-\frac{1}{Z_i^{-,h}}\frac{1}{N}\sum_{\ell=1}^{N}k_h(x_i,x_\ell)(x_\ell-x_i)
\right].
\label{eq:implemented-drift}
\end{equation}
Here, $i$ indexes the current generated sample, $j$ and $\ell$ iterate over positive and generated samples, respectively, and $\mathcal H$ is the set of kernel scales. The first term attracts the current distribution toward the positive-sample distribution, while the second repels it from the generated-sample distribution.

For the one-step planning process, the immediate action reward $r$ is identical to the final planning reward $R$. In the autonomous-driving setting, we directly use the PDM Score (PDMS) of a predicted trajectory as its reward. We obtain six actual metrics using the planning evaluator and use them to supervise the critic's predictions. The critic scores generated trajectories and aggregates the predicted metrics into a differentiable reward potential $R_\phi(c,x)$; the logarithmic scoring form and label processing are described in {Appendix~\ref{app:implementation}}. The critic is updated online with current generated samples and evaluation feedback, allowing the reward potential to adapt to changes in the generated distribution. With critic parameters and scene features fixed, we differentiate the critic with respect to its input trajectory to obtain the Reward Field Vector:
\begin{equation}
\widehat V_{R,i}
=\left.\nabla_xR_\phi(c,x)\right|_{x=x_i}.
\label{eq:implemented-reward}
\end{equation}

\begin{figure}[t]
    \centering
    \includegraphics[width=\linewidth]{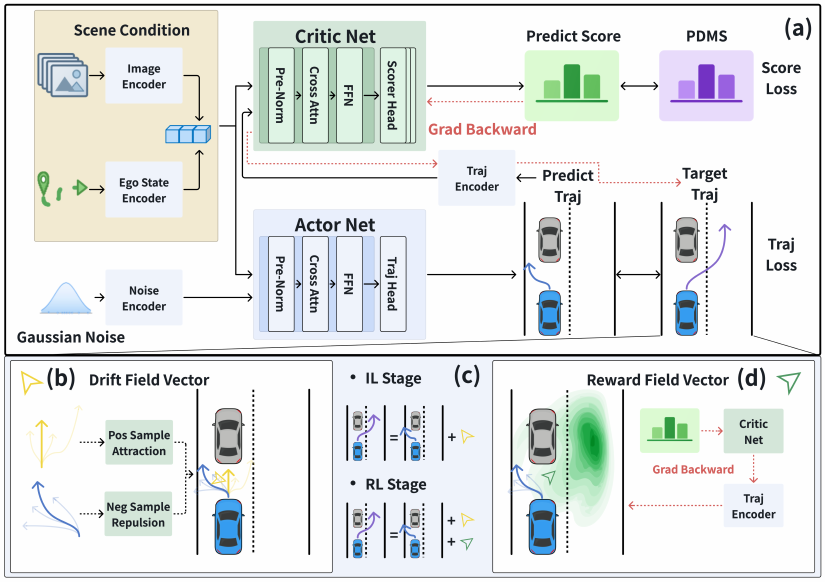}
    \caption{\textbf{Overview of FieldDrive.} (a) illustrates the overall FieldDrive architecture; (b) and (d) show the construction of the Drift Field Vector and Reward Field Vector, respectively; (c) highlights the difference in target trajectories between the two training stages.}
    \label{fig:framework}
\end{figure}

\subsection{Two-Stage Training Paradigm}
In the first stage, imitation learning uses the positive-sample distribution formed by 32 high-scoring vocabulary trajectories in the expert neighborhood and GT as its target. For each scene, we sample $N$ generated trajectory encodings $x_i=G_\theta(c,z_i)$, use generated trajectories as negative samples and the 33 trajectories as positive samples, and construct the Drift Field Vector $\widehat V_{D,i}$. Following Lemma 3, we train the generator through stop-gradient regression. During training, the metrics predicted by critic are supervised by actual PDMS metrics. For planning metric $m$, let $\tilde r_{im}$ denote the actual evaluation label and $p_{\phi,m}(c,x_i)$ the critic prediction.

The first-stage critic loss, actor loss, and total loss are
\begin{equation}
\begin{gathered}
\mathcal L_{\mathrm{critic}}
=\frac{1}{N}\sum_{i=1}^{N}\sum_{m=1}^{6}
\operatorname{BCE}\!\left(
p_{\phi,m}(c,\sg[x_i]),\tilde r_{im}
\right),\\
\mathcal L_{\mathrm{actor}}^{\mathrm{IL}}
=\frac{1}{N}\sum_{i=1}^{N}
\left\|x_i-\sg\left[x_i+\widehat V_{D,i}\right]\right\|_2^2,\\
\mathcal L_{\mathrm{IL}}
=\lambda_{\mathrm{traj}}^{\mathrm{IL}}\mathcal L_{\mathrm{actor}}^{\mathrm{IL}}
+\lambda_{\mathrm{score}}^{\mathrm{IL}}\mathcal L_{\mathrm{critic}}.
\end{gathered}
\label{eq:il-loss}
\end{equation}
Multi-positive supervision teaches the generator a diverse distribution of feasible speed and maneuver choices. The resulting samples provide both exploration coverage and reward feedback for the subsequent reinforcement-learning stage; the effect of this coverage is evaluated in Table~\ref{tab:ab_stage}.

The second stage initializes the generator from pretraining and adds reward-potential gradients to positive-sample distribution matching. The Drift Field Vector $\widehat V_{D,i}$ constrains expert behavior, while the Reward Field Vector $\widehat V_{R,i}$ guides trajectories toward high-reward regions.
Combining the positive-sample distribution-matching direction and the reward direction in a stop-gradient target yields the second-stage generator loss:
\begin{equation}
\begin{gathered}
V_i=\alpha\widehat V_{D,i}+\beta\widehat V_{R,i},\\
\mathcal L_{\mathrm{actor}}^{\mathrm{RL}}
=\frac{1}{N}\sum_{i=1}^{N}
\left\|x_i-\sg[x_i+V_i]\right\|_2^2,\\
\mathcal L_{\mathrm{RL}}
=\lambda_{\mathrm{traj}}^{\mathrm{RL}}\mathcal L_{\mathrm{actor}}^{\mathrm{RL}}
+\lambda_{\mathrm{score}}^{\mathrm{RL}}\mathcal L_{\mathrm{critic}}.
\end{gathered}
\label{eq:rl-loss}
\end{equation}
The two stages first learn a multimodal feasible distribution and then optimize it with reward feedback. At inference, zero noise $z_*$ produces the final $(x,y,\theta)$ trajectory in one pass, while vocabulary filtering and reward-gradient construction remain training-only. Further implementation details are provided in {Appendix~\ref{app:implementation}}.

\section{Experiments}

\subsection{Experimental Setup}
\paragraph{Implementation Details.}
We use pretrained DINOv2 ViT-S/14 as the visual backbone. Expert trajectories are clustered into a vocabulary of 4096 representatives; for each training scene, we select 32 high-scoring trajectories in the GT neighborhood and add the GT trajectory to form the positive-sample set. The imitation-learning (IL) stage runs for 40 epochs and learns this scene-conditioned trajectory distribution. The reinforcement-learning (RL) stage is initialized from the IL model and runs for 20 epochs. The planner predicts 8 trajectory points over the next 4 seconds and directly outputs one trajectory with a single decoding pass.

\paragraph{Dataset.}
We evaluate our model on NAVSIM, a planning-oriented benchmark built on OpenScene, a compact redistribution of nuPlan~\citep{dauner2024navsim}. It provides multi-view camera and LiDAR observations, ego status, high-definition maps, and object annotations at 2~Hz, while emphasizing challenging changes in driving intention. We train on the official \texttt{navtrain} split and evaluate on \texttt{navtest}. NAVSIM v1 reports the PDM Score (PDMS) from a 4-second non-reactive evaluation, aggregating no-at-fault collisions, drivable-area compliance, time-to-collision, comfort, and ego progress. We also use the Extended PDM Score (EPDMS) introduced for NAVSIM v2~\citep{pmlr-v305-cao25a} on the same \texttt{navtest} split for evaluation; compared with PDMS, it additionally evaluates driving-direction compliance, traffic-light compliance, lane keeping, history comfort, and extended comfort. Higher scores indicate better planning performance.

\subsection{Main Results}
Table~\ref{tab:main_v1} reports NAVSIM v1 results. FieldDrive achieves 92.1 PDMS, exceeding the RL-based trajectory-generation methods DiffusionDriveV2~\citep{zou2025diffusiondrivev2} and ReCogDrive~\citep{li2026recogdrive} by 0.9 and 1.3 points, respectively. Table~\ref{tab:latency} reports the planning speed: with one-NFE direct decoding and no trajectory reconstruction, FieldDrive reaches 546 FPS on a single H20 GPU, which is 1.26$\times$ the 434 FPS of MeanFuser~\citep{wang2026meanfuser}. With an additional scorer, FieldDrive reaches 93.3 PDMS, showing that our method also supports scorer-based selection.
\begin{table}[!htbp]
\centering
\caption{\textbf{Performance on the NAVSIMv1 navtest benchmark.} The best value in each metric is bold. $\dagger$ denotes methods with candidate scoring during inference.}
\label{tab:main_v1}
\setlength{\tabcolsep}{1.9pt}
\begin{tabular*}{\linewidth}{@{\extracolsep{\fill}}llrrrrrr@{}}
\toprule
\multirow{2}{*}{Method} & \multirow{2}{*}{Backbone} &
\multicolumn{5}{c}{Planning metrics $\uparrow$} & \multirow{2}{*}{PDMS $\uparrow$} \\
\cmidrule(lr){3-7}
&& NC & DAC & TTC & Comf. & EP & \\
\midrule
TransFuser~\citep{chitta2023transfuser} & ResNet-34 & 97.7 & 92.8 & 92.8 & \textbf{100} & 79.2 & 84.0 \\
World4Drive$^\dagger$~\citep{zheng2025world4drive} & ResNet-34 & 97.4 & 94.3 & 92.8 & \textbf{100} & 79.9 & 85.1 \\
GoalFlow~\citep{xing2025goalflow} & ResNet-34 & 98.3 & 93.8 & 94.3 & \textbf{100} & 79.8 & 85.7 \\
Hydra-MDP$^\dagger$~\citep{li2024hydra} & ResNet-34 & 98.3 & 96.0 & 94.6 & \textbf{100} & 78.7 & 86.5 \\
DiffusionDrive$^\dagger$~\citep{liao2025diffusiondrive} & ResNet-34 & 98.2 & 96.2 & 94.7 & \textbf{100} & 82.2 & 88.1 \\
MeanFuser~\citep{wang2026meanfuser} & ResNet-34 & 98.6 & 97.0 & 95.0 & \textbf{100} & 82.8 & 89.0 \\
DriveFine$^\dagger$~\citep{dang2026drivefine} & SigLIP-384 & 98.6 & 97.9 & 95.2 & 99.9 & 85.5 & 90.7 \\
ReCogDrive~\citep{li2026recogdrive} & InternVL3-2B & 97.9 & 97.3 & 94.9 & \textbf{100} & 87.3 & 90.8 \\
DiffusionDriveV2$^\dagger$~\citep{zou2025diffusiondrivev2} & ResNet-34 & 98.3 & 97.9 & 94.8 & 99.9 & 87.5 & 91.2 \\
iPad$^\dagger$~\citep{guo2026ipad} & ResNet-34 & 98.6 & 98.3 & 94.9 & \textbf{100} & 88.0 & 91.7 \\
DrivoR$^\dagger$~\citep{kirby2026driving} & DINOv2 ViT-S & \textbf{98.9} & 98.3 & \textbf{96.2} & \textbf{100} & 89.1 & 93.1 \\
\midrule
FieldDrive (direct) & DINOv2 ViT-S & 97.8 & 98.6 & 93.4 & \textbf{100} & 90.3 & 92.1 \\
FieldDrive (with scorer)$^\dagger$ & DINOv2 ViT-S & 98.1 & \textbf{98.7} & 94.5 & \textbf{100} & \textbf{91.8} & \textbf{93.3} \\
\bottomrule
\end{tabular*}
\end{table}

\FloatBarrier
Table~\ref{tab:main_v2} reports results using the NAVSIM v2 metrics on the same \texttt{navtest} split. FieldDrive achieves 89.7 EPDMS with direct trajectory decoding.

\begin{table}[!htbp]
\centering
\caption{\textbf{Performance of the NAVSIMv2 navtest benchmark.}}
\label{tab:main_v2}
\setlength{\tabcolsep}{1.9pt}
\begin{tabular*}{\linewidth}{@{\extracolsep{\fill}}lrrrrrrrrrr@{}}
\toprule
\multirow{2}{*}{Method} & \multicolumn{9}{c}{Extended planning metrics $\uparrow$} & \multirow{2}{*}{EPDMS $\uparrow$} \\
\cmidrule(lr){2-10}
& NC & DAC & DDC & TLC & EP & TTC & LK & HC & EC & \\
\midrule
Ego Status MLP~\citep{dauner2024navsim} & 93.1 & 77.9 & 92.7 & 99.6 & 86.0 & 91.5 & 89.4 & \textbf{98.3} & 85.4 & 64.0 \\
TransFuser~\citep{chitta2023transfuser} & 96.9 & 89.9 & 97.8 & 99.7 & 87.1 & 95.4 & 92.7 & \textbf{98.3} & 87.2 & 76.7 \\
DiffusionDriveV2~\citep{zou2025diffusiondrivev2} & 97.7 & 96.6 & 99.2 & \textbf{99.8} & \textbf{88.9} & 97.2 & 96.0 & 97.8 & \textbf{91.0} & 85.5 \\
Latent-WAM~\citep{wang2026latentwam} & 98.1 & 97.3 & \textbf{99.6} & \textbf{99.8} & 87.7 & 97.3 & \textbf{97.6} & 98.1 & 87.3 & 89.3 \\
MeanFuser~\citep{wang2026meanfuser} & 98.3 & 97.2 & \textbf{99.6} & \textbf{99.8} & 87.6 & 97.4 & 97.3 & \textbf{98.3} & 88.2 & 89.5 \\
\midrule
FieldDrive (direct) & \textbf{98.5} & \textbf{99.0} & \textbf{99.6} & 99.6 & 88.7 & \textbf{98.0} & 94.3 & 98.1 & 73.7 & \textbf{89.7} \\
\bottomrule
\end{tabular*}
\end{table}

\subsection{Ablation Studies}
\paragraph{Effect of the Number of Positive Trajectories.}
To show that first-stage trajectory diversity is important for second-stage reinforcement learning performance, we use different numbers of vocabulary trajectories as positive samples for first-stage imitation learning, inducing different levels of diversity in generated trajectories. Detailed results are reported in Table~\ref{tab:ab_stage}. As the number of positive samples increases from 1 to 33, the pairwise ADE of generated trajectories increases from 0.65 to 2.25, and models with greater diversity also achieve substantially better final trajectory performance after second-stage reinforcement learning post-training. These results show that first-stage diversity is necessary for reinforcement learning post-training. The table also shows the substantial performance improvement brought by reinforcement learning.

\begin{table}[!htbp]
\centering
\caption{\textbf{Effect of positive-sample count.} IL diversity reports pairwise ADE/FDE and maximum ADE/FDE to the feasible trajectory set.}
\label{tab:ab_stage}
\setlength{\tabcolsep}{3pt}
\begin{tabular*}{\linewidth}{@{\extracolsep{\fill}}l c cccc c c@{}}
\toprule
\multirow{2}{*}{Positive set} & \multirow{2}{*}{Count} & \multicolumn{4}{c}{IL diversity} & \multirow{2}{*}{IL PDMS $\uparrow$} & \multirow{2}{*}{RL PDMS $\uparrow$} \\
\cmidrule(lr){3-6}
&& \shortstack{Pair\\ADE} & \shortstack{Pair\\FDE} & \shortstack{Max\\ADE} & \shortstack{Max\\FDE} & & \\
\midrule
GT only & 1 & 0.65 & 1.48 & 2.16 & 5.12 & \textbf{84.65} & 90.64 \\
4 voc. traj. + GT & 5 & 0.92 & 1.86 & 2.75 & 5.86 & 83.97 & 91.63 \\
16 voc. traj. + GT & 17 & 1.52 & 2.77 & 4.56 & 8.41 & 81.21 & 91.70 \\
32 voc. traj. + GT & 33 & \textbf{2.25} & \textbf{3.87} & \textbf{6.81} & \textbf{11.69} & 79.34 & \textbf{92.14} \\
\bottomrule
\end{tabular*}
\end{table}

\begin{table}[!htbp]
\centering
\caption{\textbf{Decoding speed.} Baseline results are from MeanFuser~\citep{wang2026meanfuser}.}
\label{tab:latency}
\begin{tabular}{lrr}
\toprule
Method & Plan FPS $\uparrow$ & PDMS $\uparrow$ \\
\midrule
TransFuser~\citep{chitta2023transfuser} & \textbf{3934} & 84.0 \\
Hydra-MDP~\citep{li2024hydra} & 25 & 86.5 \\
DiffusionDrive~\citep{liao2025diffusiondrive} & 75 & 88.1 \\
GoalFlow~\citep{xing2025goalflow} & 11 & 85.7 \\
MeanFuser~\citep{wang2026meanfuser} & 434 & 89.0 \\
\midrule
FieldDrive (direct) & 546 & \textbf{92.1} \\
\bottomrule
\end{tabular}
\end{table}

\FloatBarrier

\paragraph{Field Vector components ablation.}
The RL stage combines the Drift Field Vector and Reward Field Vector. Table~\ref{tab:ab_field_components} shows that either Field Vector alone is insufficient: Drift alone mainly preserves the expert region, whereas reward-only updates can leave that region. Their combination achieves 92.14 PDMS. Moreover, experiments in {Appendix~\ref{app:update_direction}} verify that the gradient provided by the critic network accurately serves as the Reward Field Vector: updating trajectories along this direction consistently improves their mean rewards.

\paragraph{Scorer-compatible proposal quality.}
With additional scorer, FieldDrive achieve 93.34 PDMS. We compare FieldDrive and DrivoR after applying the scorer with the same proposal-count protocol. FieldDrive is consistently better from 4 to 64 proposals. The advantage is more pronounced when fewer proposals are used. The results indicate that our model ensures the overall quality of the generated samples.

\begin{table}[!htbp]
\centering
\caption{\textbf{Field-vector ablation.}}
\label{tab:ab_field_components}
\begin{tabular}{lccc}
\toprule
Setting & Drift & Reward & PDMS $\uparrow$ \\
\midrule
Drift only & Yes & No & 85.58 \\
Reward only & No & Yes & 84.05 \\
Drift + Reward & Yes & Yes & \textbf{92.14} \\
\bottomrule
\end{tabular}
\end{table}

\begin{table}[!htbp]
\centering
\caption{\textbf{Scorer compatibility.}}
\label{tab:ab_scorer}
\begin{tabular}{l*{5}{c@{}l}}
\toprule
Method & 4 && 8 && 16 && 32 && 64 & \\
\midrule
DrivoR$^\dagger$ & 89.99 && 91.55 && 92.32 && 92.89 && 93.12 & \\
FieldDrive$^\dagger$ & \textbf{90.98} & \textsuperscript{\textcolor{blue}{+0.99}} & \textbf{92.15} & \textsuperscript{\textcolor{blue}{+0.60}} & \textbf{92.75} & \textsuperscript{\textcolor{blue}{+0.43}} & \textbf{93.00} & \textsuperscript{\textcolor{blue}{+0.11}} & \textbf{93.34} & \textsuperscript{\textcolor{blue}{+0.22}} \\
\bottomrule
\end{tabular}
\end{table}

\FloatBarrier
\subsection{Qualitative Results}
\begin{figure}[htbp]
    \centering
    \begin{subfigure}[t]{0.32\linewidth}
        \centering
        \includegraphics[width=\linewidth,height=4cm,keepaspectratio]{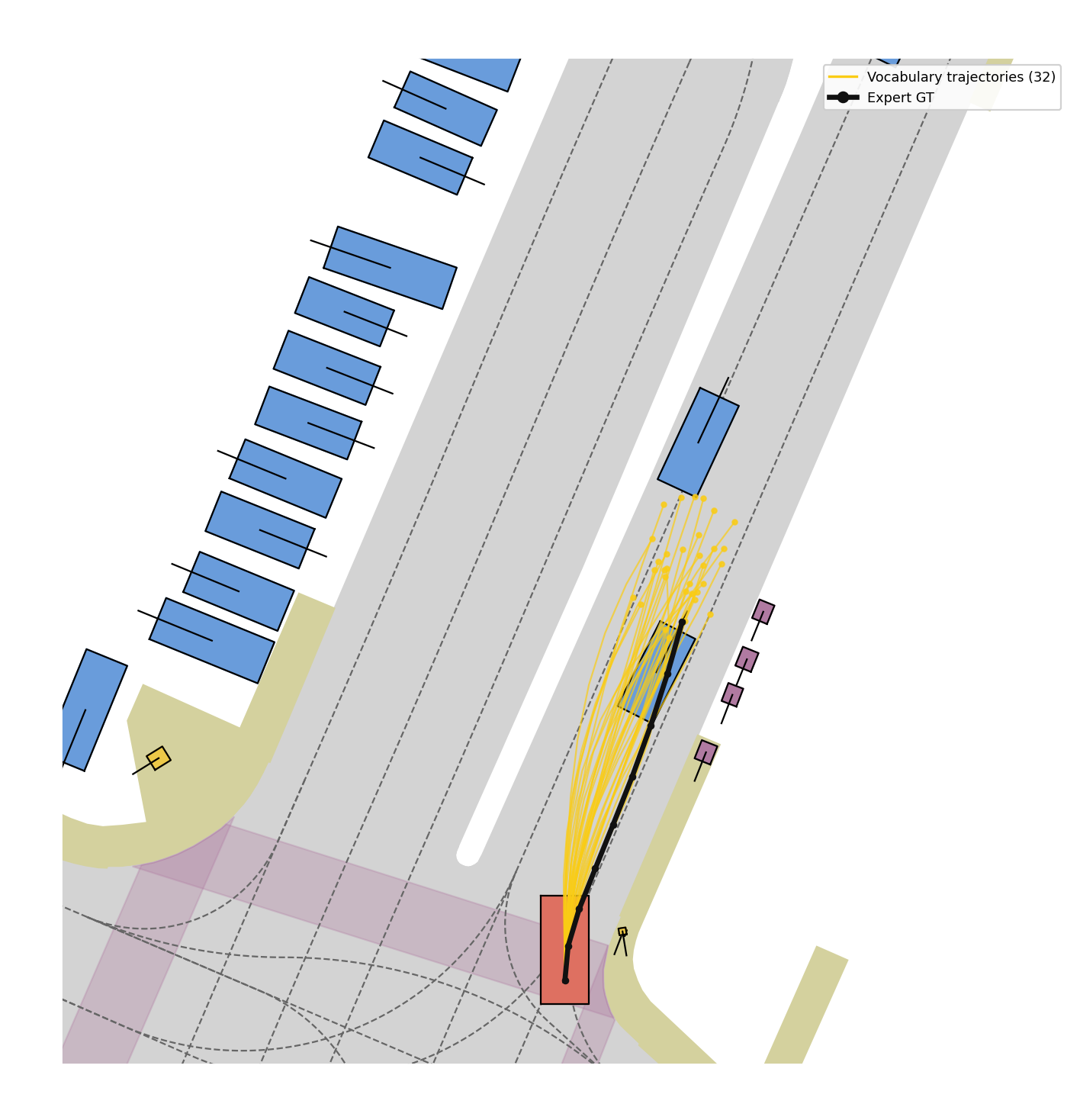}
        \caption{Positive samples.}
        \label{fig:qualitative-voc}
    \end{subfigure}
    \hfill
    \begin{subfigure}[t]{0.32\linewidth}
        \centering
        \includegraphics[width=\linewidth,height=4cm,keepaspectratio]{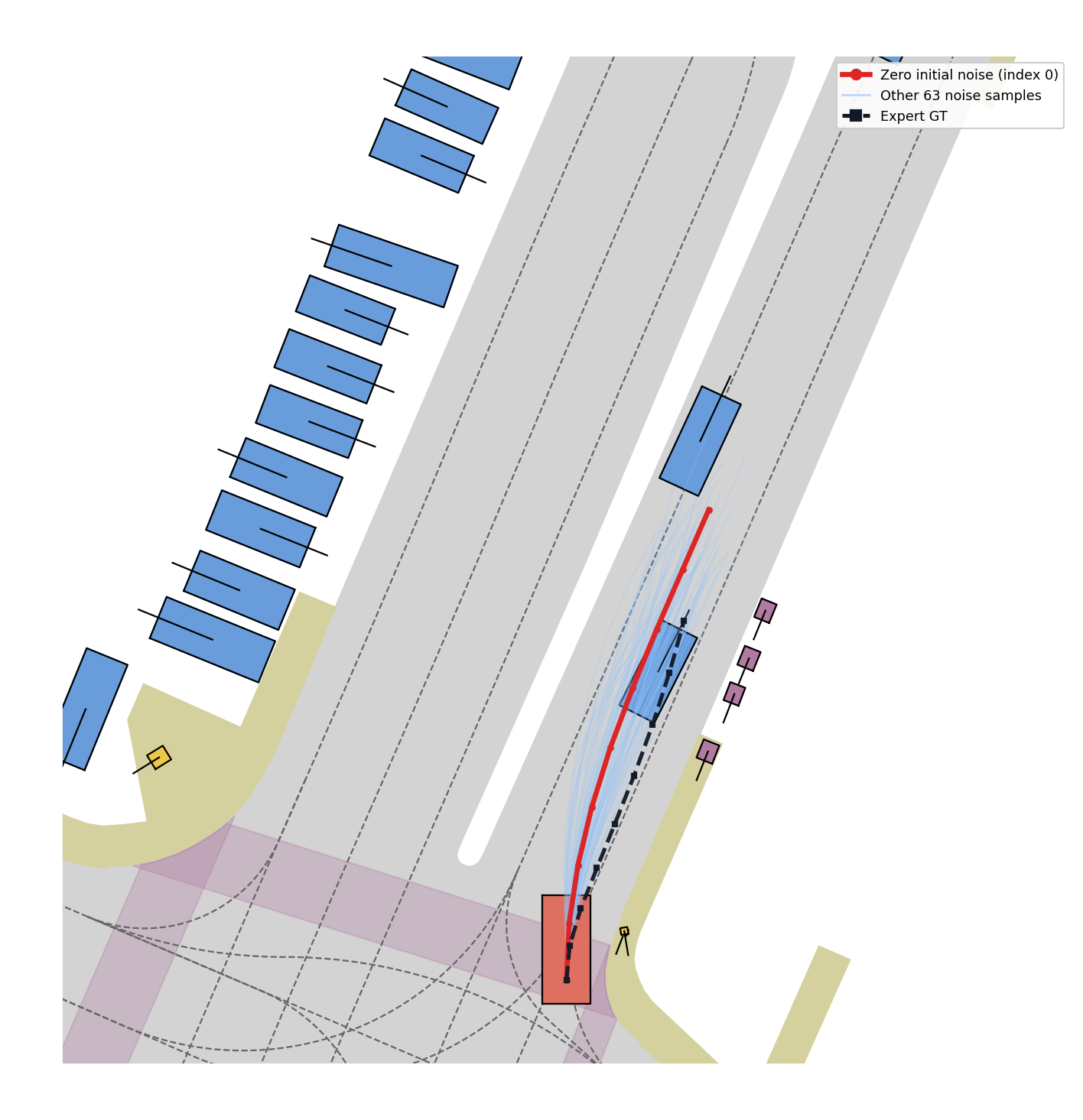}
        \caption{FieldDrive after IL.}
        \label{fig:qualitative-il}
    \end{subfigure}
    \hfill
    \begin{subfigure}[t]{0.32\linewidth}
        \centering
        \includegraphics[width=\linewidth,height=4cm,keepaspectratio]{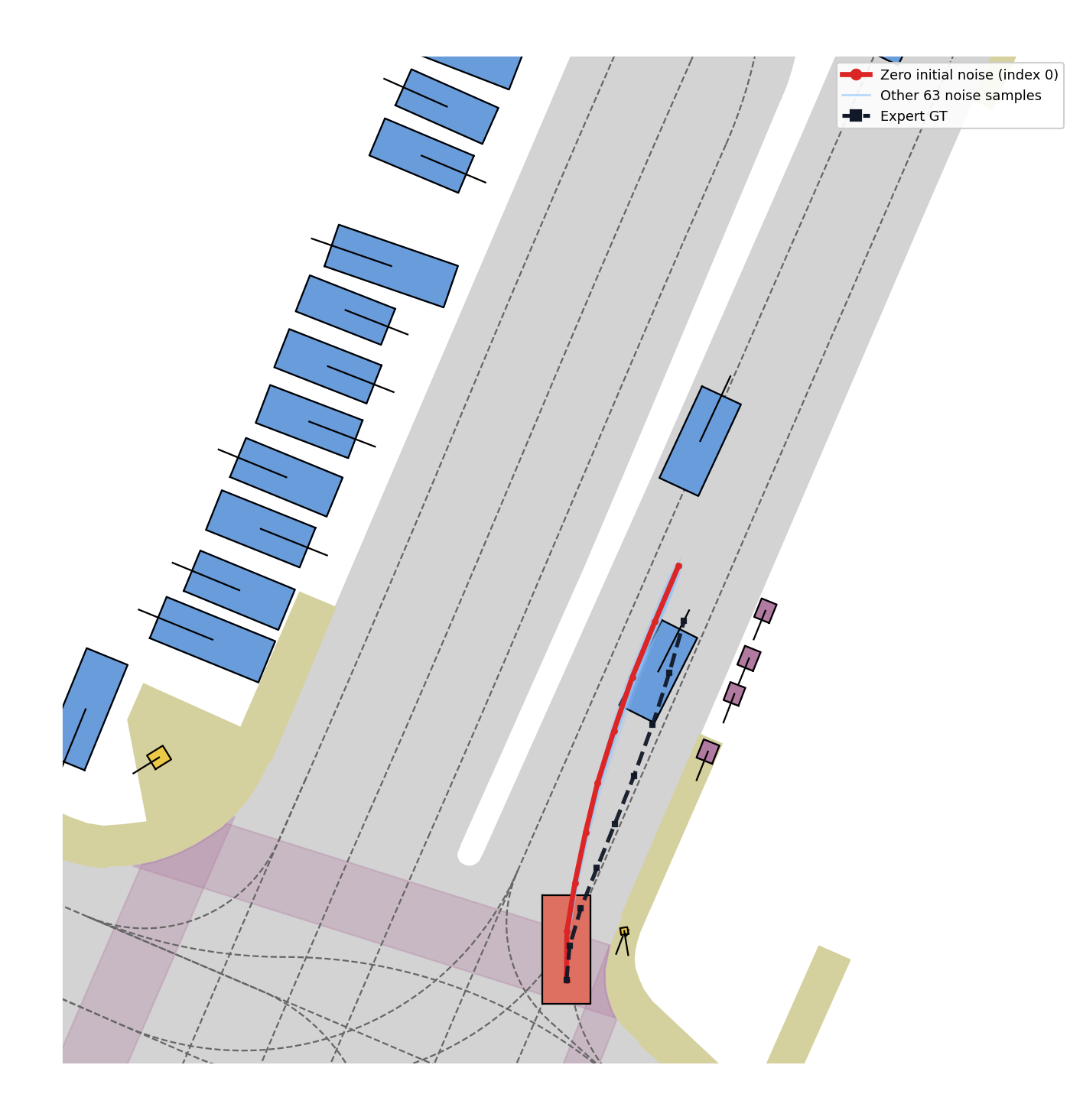}
        \caption{FieldDrive after RL.}
        \label{fig:qualitative-rl}
    \end{subfigure}
    \caption{Trajectory distributions of positive samples and the model output.}
    \label{fig:qualitative}
\end{figure}

Figure~\ref{fig:qualitative} compares the vocabulary positives with trajectories generated after IL and RL. IL covers multiple local speed and maneuver choices, while RL concentrates the generated distribution toward the high-scoring region.

\section{Conclusion}
In this work, we propose FieldDrive, an efficient framework for trajectory decoding and optimization. We analyze the origin of the Drift Field Vector and construct a Reward Field Vector accordingly to guide reinforcement learning for a generative model. This approach uses the strong fitting capacity of generative models to balance reinforcement learning's exploration and optimization requirements, replacing multi-step trajectory generation with one-step inference. Experiments on NAVSIM v1 and v2 demonstrate that FieldDrive achieves efficient direct trajectory planning. We hope that our work will further advance the use of generative models in autonomous driving.

\FloatBarrier
\subsection*{AI use statement}
In this work, we used generative AI tools to assist with literature search and organization, research ideation and methodology discussion, formulation and checking of theoretical arguments, manuscript drafting, translation and language editing, and auxiliary development and analysis of experimental code. The authors reviewed and verified all AI-assisted text, mathematical claims, citations, code, figures, and analyses against the underlying literature, derivations, implementations, and experimental records. The authors take full responsibility for the final content of this work, including all text, claims, and artifacts produced with the assistance of generative AI.

\ificlrfinal
\subsubsection*{Acknowledgments}
This work is supported by the National Natural Science Foundation of China International Collaboration Fund for Creative Research Teams W2641024 and National Natural Science Foundation of China 62673477.
\fi
\bibliography{references}
\bibliographystyle{iclr2027_conference}
\clearpage
\appendix
\numberwithin{equation}{section}
\section{Theoretical Derivations}
\label{app:theory}

\subsection{Regularity Conditions and Proof of Lemma 1}
\label{app:lemma1}

Throughout this appendix, the scene condition \(c\) is fixed. Let \(P\) and
\(Q\) be probability measures on \(\mathbb{R}^{d_x}\) with finite second
moments. We assume that the kernel \(k\) is symmetric, positive definite, and
continuously differentiable with respect to both inputs. In addition, the
kernel values, their first derivatives, and the generator Jacobian are assumed
to satisfy the integrability conditions required to exchange differentiation
and expectation. The resulting vector fields are assumed to belong to
\(L^2(Q)\). Gaussian kernels and finite empirical measures satisfy these
conditions. The following derivation does not require \(Q\) to admit a
Lebesgue density.

Let \(H\) be a finite signed measure with zero total mass, and consider
feasible perturbations \(Q+\varepsilon H\) that remain probability measures.
For the half-squared Gaussian-kernel MMD energy,

\begin{equation}
\begin{aligned}
\mathcal{E}_{\mathrm{MMD}}(Q+\varepsilon H)
-
\mathcal{E}_{\mathrm{MMD}}(Q)
&=
\varepsilon
\int
\left[
\int k(x,x')\,\mathrm{d}Q(x')
-
\int k(x,y)\,\mathrm{d}P(y)
\right]
\mathrm{d}H(x)
\\
&\quad+
\frac{\varepsilon^2}{2}
\iint
k(x,x')\,
\mathrm{d}H(x)\,
\mathrm{d}H(x').
\end{aligned}
\label{eq:app-mmd-variation-expansion}
\end{equation}

The two generated-distribution arguments in the self-interaction term produce
identical first-order contributions. The factor \(1/2\) in the energy cancels
the duplication. Define the sample-interaction potential

\begin{equation}
\ell_Q(x)
=
\mathbb{E}_{x'\sim Q}
\left[
k(x,x')
\right]
-
\mathbb{E}_{y\sim P}
\left[
k(x,y)
\right].
\label{eq:app-sample-potential}
\end{equation}

Reading the coefficient of \(\varepsilon\) in
Eq.~\eqref{eq:app-mmd-variation-expansion} gives

\begin{equation}
\frac{\delta\mathcal{E}_{\mathrm{MMD}}}{\delta Q}(x)
=
\ell_Q(x).
\label{eq:app-mmd-functional-derivative}
\end{equation}

The functional derivative is defined up to an additive constant because
admissible perturbations preserve the total probability mass. Such a constant
does not affect the spatial gradient. If the full squared MMD,
\(\operatorname{MMD}_k^2\), is used instead of the half-squared MMD energy,
both the functional derivative and the resulting field vector are multiplied
by \(2\).

To characterize the corresponding transport direction, let \(v\) be a
sufficiently smooth vector field satisfying the required integrability
conditions, and define the transported measure

\begin{equation}
Q_\varepsilon
=
(\operatorname{Id}+\varepsilon v)_{\#}Q.
\label{eq:app-transport-map}
\end{equation}

Differentiating the energy with respect to the transport parameter gives

\begin{equation}
\left.
\frac{\mathrm{d}}{\mathrm{d}\varepsilon}
\mathcal{E}_{\mathrm{MMD}}(Q_\varepsilon)
\right|_{\varepsilon=0}
=
\int
\left\langle
\nabla_x
\frac{\delta\mathcal{E}_{\mathrm{MMD}}}{\delta Q}(x),
v(x)
\right\rangle
\mathrm{d}Q(x).
\label{eq:app-transport-derivative}
\end{equation}

Choosing the transport field as

\begin{equation}
V_{\mathrm{MMD}}(x)
=
-\nabla_x
\frac{\delta\mathcal{E}_{\mathrm{MMD}}}{\delta Q}(x)
\label{eq:app-mmd-field-definition}
\end{equation}

yields

\begin{equation}
\left.
\frac{\mathrm{d}}{\mathrm{d}\varepsilon}
\mathcal{E}_{\mathrm{MMD}}(Q_\varepsilon)
\right|_{\varepsilon=0}
=
-
\int
\left\|
V_{\mathrm{MMD}}(x)
\right\|_2^2
\mathrm{d}Q(x)
\leq 0.
\label{eq:app-mmd-descent}
\end{equation}

Thus, \(V_{\mathrm{MMD}}\) is a first-order descent direction for the MMD
energy under sample-space transport.

For the Gaussian kernel

\begin{equation}
k_\sigma(x,y)
=
\exp\left(
-\frac{\|x-y\|_2^2}{2\sigma^2}
\right),
\label{eq:app-gaussian-kernel}
\end{equation}

the gradient with respect to the first input is

\begin{equation}
\nabla_x k_\sigma(x,y)
=
-\frac{1}{\sigma^2}
k_\sigma(x,y)(x-y)
=
\frac{1}{\sigma^2}
k_\sigma(x,y)(y-x).
\label{eq:app-gaussian-gradient}
\end{equation}

Substituting Eq.~\eqref{eq:app-gaussian-gradient} into
Eq.~\eqref{eq:app-mmd-field-definition} gives

\begin{equation}
V_{\mathrm{MMD}}(x)
=
\frac{1}{\sigma^2}
\left[
\mathbb{E}_{y\sim P}
\left[
k_\sigma(x,y)(y-x)
\right]
-
\mathbb{E}_{x'\sim Q}
\left[
k_\sigma(x,x')(x'-x)
\right]
\right].
\label{eq:app-mmd-field}
\end{equation}

The first term in Eq.~\eqref{eq:app-mmd-field} attracts generated samples
toward the reference distribution, whereas the second term repels generated
samples from the current generated distribution. For a nonnegative weighted
sum of Gaussian kernels, the corresponding MMD energies and field vectors add
linearly with the same weights.

Now consider the conditional generator

\begin{equation}
x=G_\theta(c,z),
\qquad
z\sim p_z,
\end{equation}

and let

\begin{equation}
Q_\theta
=
\left(G_\theta(c,\cdot)\right)_{\#}p_z.
\label{eq:app-generator-distribution}
\end{equation}

Define the generator Jacobian as

\begin{equation}
J_\theta(c,z)
=
\frac{\partial G_\theta(c,z)}{\partial\theta}.
\label{eq:app-generator-jacobian}
\end{equation}

For an independent latent variable \(z'\), let

\begin{equation}
x'=G_\theta(c,z').
\end{equation}

Differentiating the MMD energy with respect to the generator parameters gives

\begin{equation}
\begin{aligned}
\nabla_\theta
\mathcal{E}_{\mathrm{MMD}}(Q_\theta)
&=
\frac{1}{2}
\mathbb{E}_{z,z'}
\left[
J_\theta(c,z)^{\mathsf T}
\nabla_1 k(x,x')
+
J_\theta(c,z')^{\mathsf T}
\nabla_2 k(x,x')
\right]
\\
&\quad
-
\mathbb{E}_{z,y}
\left[
J_\theta(c,z)^{\mathsf T}
\nabla_1 k(x,y)
\right],
\end{aligned}
\label{eq:app-mmd-parameter-gradient-expanded}
\end{equation}

where \(\nabla_1 k\) and \(\nabla_2 k\) denote derivatives with respect to
the first and second kernel inputs, respectively.

Because the kernel is symmetric, exchanging \(z\) and \(z'\) makes the two
generated-sample terms in Eq.~\eqref{eq:app-mmd-parameter-gradient-expanded}
identical. Combining these terms with the positive-sample term gives

\begin{equation}
\nabla_\theta
\mathcal{E}_{\mathrm{MMD}}(Q_\theta)
=
-
\mathbb{E}_{z}
\left[
J_\theta(c,z)^{\mathsf T}
V_{\mathrm{MMD}}(G_\theta(c,z))
\right].
\label{eq:app-mmd-parameter-gradient}
\end{equation}

This derivation accounts for the dependence of both generated samples in the
self-interaction term on the generator parameters. Neither generated-sample
branch can be omitted from the original MMD parameter gradient. The spatial
gradient in Eq.~\eqref{eq:app-mmd-field} is taken with \(Q\) fixed; it is not
a total derivative through the dependence of
\(\ell_Q(G_\theta(c,z))\) on the generator parameters.

\subsection{Proof of Lemma 2}
\label{app:lemma2}

Throughout this subsection, the scene condition \(c\) and the critic
parameters \(\phi\) are fixed. Let \(R_\phi(c,x)\) be a continuously
differentiable critic-based reward surrogate defined on the trajectory space.
We assume that \(R_\phi(c,x)\), its spatial gradient, and the product of its
spatial gradient with the generator Jacobian satisfy the integrability
conditions required for the corresponding expectations and for exchanging
differentiation and integration.

Define the negative expected reward energy as

\begin{equation}
\mathcal{E}_{R}(Q)
=
-
\mathbb{E}_{x\sim Q}
\left[
R_\phi(c,x)
\right].
\label{eq:app-reward-energy}
\end{equation}

Let \(H\) be a finite signed measure with zero total mass, and consider a
feasible perturbation \(Q+\varepsilon H\). The change in the reward energy is

\begin{equation}
\mathcal{E}_{R}(Q+\varepsilon H)
-
\mathcal{E}_{R}(Q)
=
-
\varepsilon
\int
R_\phi(c,x)\,
\mathrm{d}H(x).
\label{eq:app-reward-variation}
\end{equation}

Therefore, the functional derivative of the negative expected reward energy is

\begin{equation}
\frac{\delta\mathcal{E}_{R}}{\delta Q}(x)
=
-
R_\phi(c,x).
\label{eq:app-reward-functional-derivative}
\end{equation}

Following the definition of the energy-induced field vector, the reward field
is given by

\begin{equation}
V_R(x)
=
-
\nabla_x
\frac{\delta\mathcal{E}_{R}}{\delta Q}(x)
=
\nabla_xR_\phi(c,x).
\label{eq:app-reward-field}
\end{equation}

To verify that this vector increases the expected reward, consider the
transported distribution

\begin{equation}
Q_\varepsilon
=
\left(
\operatorname{Id}
+
\varepsilon V_R
\right)_{\#}Q.
\label{eq:app-reward-transport}
\end{equation}

The derivative of the expected reward along this transport is

\begin{equation}
\begin{aligned}
\left.
\frac{\mathrm{d}}{\mathrm{d}\varepsilon}
\mathbb{E}_{x\sim Q_\varepsilon}
\left[
R_\phi(c,x)
\right]
\right|_{\varepsilon=0}
&=
\mathbb{E}_{x\sim Q}
\left[
\left\langle
\nabla_xR_\phi(c,x),
V_R(x)
\right\rangle
\right]
\\
&=
\mathbb{E}_{x\sim Q}
\left[
\left\|
\nabla_xR_\phi(c,x)
\right\|_2^2
\right]
\geq 0.
\end{aligned}
\label{eq:app-reward-ascent}
\end{equation}

Thus, \(V_R\) is a first-order ascent direction for the expected critic
reward, or equivalently a first-order descent direction for the negative
expected reward energy.

For the conditional generator

\begin{equation}
x=G_\theta(c,z),
\qquad
z\sim p_z,
\end{equation}

define the expected reward objective as

\begin{equation}
\mathcal{J}_{R}(\theta)
=
\mathbb{E}_{z}
\left[
R_\phi
\left(
c,G_\theta(c,z)
\right)
\right].
\label{eq:app-reward-objective}
\end{equation}

Let

\begin{equation}
J_\theta(c,z)
=
\frac{\partial G_\theta(c,z)}{\partial\theta}
\end{equation}

denote the generator Jacobian. Applying the chain rule gives

\begin{equation}
\nabla_\theta\mathcal{J}_{R}(\theta)
=
\mathbb{E}_{z}
\left[
J_\theta(c,z)^{\mathsf T}
\nabla_xR_\phi(c,x)
\right],
\qquad
x=G_\theta(c,z).
\label{eq:app-reward-parameter-gradient}
\end{equation}

Since

\begin{equation}
\mathcal{E}_{R}(Q_\theta)
=
-\mathcal{J}_{R}(\theta),
\end{equation}

we also have

\begin{equation}
\nabla_\theta
\mathcal{E}_{R}(Q_\theta)
=
-
\mathbb{E}_{z}
\left[
J_\theta(c,z)^{\mathsf T}
V_R
\left(
G_\theta(c,z)
\right)
\right]
=
-
\nabla_\theta\mathcal{J}_{R}(\theta).
\label{eq:app-reward-energy-gradient}
\end{equation}

Therefore, minimizing the negative expected reward energy is equivalent to
maximizing the expected critic reward. When the reward field is used in the
stop-gradient regression target of Lemma~3, the resulting generator update
follows the reward-improvement direction at the current parameters.

These equalities apply to a fixed differentiable reward surrogate. In the
actual implementation, the critic is trained using non-differentiable
planning-evaluation labels and is updated throughout training. Consequently,
the reward field is recomputed at each iteration, and the complete training
process should be understood as a sequence of local reward-field updates
rather than the exact gradient flow of one fixed global reward functional.

\subsection{Proof of Lemma 3 and the Empirical-Sample Form}
\label{app:lemma3}

This subsection proves the local first-order equivalence between the
stop-gradient regression loss and the energy-induced field-vector update. It
also gives the corresponding finite-sample form used in implementation.

Let \(\bar{\theta}\) denote the current generator parameters, and define

\begin{equation}
\bar{x}(z)
=
G_{\bar{\theta}}(c,z),
\qquad
\bar{V}(z)
=
V\bigl(\bar{x}(z)\bigr),
\end{equation}

where \(V\) denotes either the Drift field vector, the reward field vector, or
their weighted combination. The target is constructed at the current
parameters and then frozen:

\begin{equation}
t(z)
=
\operatorname{stopgrad}
\left[
\bar{x}(z)+\eta\bar{V}(z)
\right].
\label{eq:app-frozen-target}
\end{equation}

For arbitrary generator parameters \(\theta\), define the stop-gradient
regression loss

\begin{equation}
\mathcal{L}_{\mathrm{vec}}(\theta;\bar{\theta})
=
\frac{1}{2}
\mathbb{E}_{z}
\left[
\left\|
G_\theta(c,z)-t(z)
\right\|_2^2
\right].
\label{eq:app-vector-loss}
\end{equation}

Because the target \(t(z)\) is treated as a constant during differentiation,

\begin{equation}
\nabla_\theta
\mathcal{L}_{\mathrm{vec}}(\theta;\bar{\theta})
=
\mathbb{E}_{z}
\left[
J_\theta(c,z)^{\mathsf T}
\left(
G_\theta(c,z)-t(z)
\right)
\right],
\label{eq:app-vector-loss-gradient}
\end{equation}

where

\begin{equation}
J_\theta(c,z)
=
\frac{\partial G_\theta(c,z)}{\partial\theta}.
\end{equation}

Evaluating Eq.~\eqref{eq:app-vector-loss-gradient} at the current parameters
\(\theta=\bar{\theta}\) gives

\begin{equation}
\left.
\nabla_\theta
\mathcal{L}_{\mathrm{vec}}(\theta;\bar{\theta})
\right|_{\theta=\bar{\theta}}
=
-\eta
\mathbb{E}_{z}
\left[
J_{\bar{\theta}}(c,z)^{\mathsf T}
\bar{V}(z)
\right].
\label{eq:app-vector-gradient-current}
\end{equation}

For an energy functional \(\mathcal{E}(Q_\theta)\) whose field vector is
\(V\), the parameter-gradient identity is

\begin{equation}
\nabla_\theta\mathcal{E}(Q_\theta)
=
-
\mathbb{E}_{z}
\left[
J_\theta(c,z)^{\mathsf T}
V\bigl(G_\theta(c,z)\bigr)
\right].
\label{eq:app-general-energy-gradient}
\end{equation}

Combining Eqs.~\eqref{eq:app-vector-gradient-current} and
\eqref{eq:app-general-energy-gradient} yields

\begin{equation}
\left.
\nabla_\theta
\mathcal{L}_{\mathrm{vec}}(\theta;\bar{\theta})
\right|_{\theta=\bar{\theta}}
=
\eta
\left.
\nabla_\theta
\mathcal{E}(Q_\theta)
\right|_{\theta=\bar{\theta}}.
\label{eq:app-vector-energy-equivalence}
\end{equation}

Therefore, at the current parameters and with the target frozen, minimizing
the stop-gradient regression loss produces the same first-order descent
direction as minimizing the corresponding distributional energy. This is a
local relation and does not imply that the updated generator output is exactly
equal to the frozen target after a finite optimization step.

For the pure reward field \(V_R=\nabla_xR_\phi(c,x)\), the corresponding energy
is \(\mathcal{E}_R(Q_\theta)=-\mathcal{J}_R(\theta)\). In this case,

\begin{equation}
\left.
\nabla_\theta
\mathcal{L}_{\mathrm{vec}}
\right|_{\theta=\bar{\theta}}
=
-\eta
\left.
\nabla_\theta
\mathcal{J}_R(\theta)
\right|_{\theta=\bar{\theta}},
\end{equation}

so minimizing the regression loss maximizes the expected critic reward to
first order.

\paragraph{Empirical-sample form.}

Consider \(N\) generated samples

\begin{equation}
x_i
=
G_\theta(c,z_i),
\qquad
i=1,\ldots,N,
\end{equation}

and \(M\) positive samples \(y_j\), \(j=1,\ldots,M\). The empirical
half-squared MMD including diagonal terms is

\begin{equation}
\widehat{\mathcal{E}}_{\mathrm{MMD}}
=
\frac{1}{2N^2}
\sum_{i=1}^{N}
\sum_{\ell=1}^{N}
k(x_i,x_\ell)
+
\frac{1}{2M^2}
\sum_{j=1}^{M}
\sum_{m=1}^{M}
k(y_j,y_m)
-
\frac{1}{NM}
\sum_{i=1}^{N}
\sum_{j=1}^{M}
k(x_i,y_j).
\label{eq:app-empirical-mmd}
\end{equation}

Let \(\nabla_1 k\) denote the derivative with respect to the first kernel
input. Differentiating Eq.~\eqref{eq:app-empirical-mmd} with respect to a
generated sample \(x_i\), while accounting for both occurrences of \(x_i\) in
the generated-sample self-interaction term, gives the empirical field

\begin{equation}
\widehat{V}_{\mathrm{MMD},i}
=
\frac{1}{M}
\sum_{j=1}^{M}
\nabla_1 k(x_i,y_j)
-
\frac{1}{N}
\sum_{\ell=1}^{N}
\nabla_1 k(x_i,x_\ell).
\label{eq:app-empirical-mmd-field}
\end{equation}

Consequently, the generator parameter gradient is

\begin{equation}
\nabla_\theta
\widehat{\mathcal{E}}_{\mathrm{MMD}}
=
-
\frac{1}{N}
\sum_{i=1}^{N}
J_\theta(c,z_i)^{\mathsf T}
\widehat{V}_{\mathrm{MMD},i}.
\label{eq:app-empirical-mmd-gradient}
\end{equation}

For a Gaussian kernel, the diagonal term
\(k(x_i,x_i)=1\) has zero derivative. If an unbiased empirical MMD estimator
that excludes diagonal terms is used instead, the normalization coefficients
in both the generated-sample self-interaction term and the corresponding
field must be changed consistently.

The practical actor loss uses the combined field \(V_i\) and omits the factor
\(1/2\):

\begin{equation}
\mathcal{L}_{\mathrm{actor}}
=
\frac{1}{N}
\sum_{i=1}^{N}
\left\|
x_i
-
\operatorname{stopgrad}
\left[
x_i+V_i
\right]
\right\|_2^2.
\label{eq:app-practical-actor-loss}
\end{equation}

When \(V_i\) is frozen at the current iteration, the gradient of this practical
loss is

\begin{equation}
\left.
\nabla_\theta
\mathcal{L}_{\mathrm{actor}}
\right|_{\theta=\bar{\theta}}
=
-
\frac{2}{N}
\sum_{i=1}^{N}
J_{\bar{\theta}}(c,z_i)^{\mathsf T}
V_i.
\label{eq:app-practical-actor-gradient}
\end{equation}

The factor of two in Eq.~\eqref{eq:app-practical-actor-gradient} results from
the absence of \(1/2\) in the implementation loss and can be absorbed into
the learning rate.

Finally, parameter sharing couples the updates of different generated
samples. Let \(\eta_\theta\) denote the actor learning rate and suppose that only
the actor regression term is optimized. A first-order Taylor expansion gives

\begin{equation}
x_i^{\mathrm{new}}-x_i
=
\frac{2\eta_\theta}{N}
\sum_{j=1}^{N}
J_iJ_j^{\mathsf T}V_j
+
O(\eta_\theta^2),
\label{eq:app-sample-update}
\end{equation}

where

\begin{equation}
J_i
=
J_{\bar{\theta}}(c,z_i).
\end{equation}

Thus, the parameter update is not equivalent to independently moving every
sample exactly to its individual frozen target. The samples are coupled
through the shared generator parameters. In the complete training procedure,
the critic loss, critic updates, and optimizer dynamics introduce additional
effects beyond the actor field-vector gradient.

\subsection{A Local Potential Interpretation of the Normalized Drift Field}
\label{app:normalized}

The theoretical field in Lemma~1 is derived from a Gaussian-kernel MMD
energy. The implementation uses a normalized multi-scale affinity field.
Therefore, the implemented field is not, in general, the exact gradient of a
single fixed global MMD energy. This subsection gives its local potential
interpretation.

At a given training iteration, let
\(\{x_i\}_{i=1}^{N}\) denote the generated trajectory encodings and let
\(\{y_j\}_{j=1}^{M}\) denote the positive trajectory encodings. Define the
combined sample set

\begin{equation}
\mathcal{S}
=
\{s_\ell\}_{\ell=1}^{N+M}
=
\{x_i\}_{i=1}^{N}
\cup
\{y_j\}_{j=1}^{M}.
\end{equation}

For each kernel scale \(h\in\mathcal{H}\), define the unnormalized Drift
kernel

\begin{equation}
k_h(x_i,s_\ell)
=
\exp\left(-\frac{\|x_i-s_\ell\|_2}{h}\right).
\label{eq:app-unnormalized-kernel}
\end{equation}

For the empirical positive and generated distributions, we use uniform
sample weights. The normalization factors are therefore

\begin{equation}
Z_i^{+,h}
=
\frac{1}{M}\sum_{j=1}^{M}k_h(x_i,y_j),
\qquad
Z_i^{-,h}
=
\frac{1}{N}\sum_{\ell=1}^{N}k_h(x_i,x_\ell).
\label{eq:app-normalization-coefficients}
\end{equation}

The empirical Drift field is the normalized attraction--repulsion field

\begin{equation}
\widehat{V}_{D,i}
=
\sum_{h\in\mathcal{H}}
\left[
\frac{1}{Z_i^{+,h}}
\frac{1}{M}\sum_{j=1}^{M}
k_h(x_i,y_j)(y_j-x_i)
-
\frac{1}{Z_i^{-,h}}
\frac{1}{N}\sum_{\ell=1}^{N}
k_h(x_i,x_\ell)(x_\ell-x_i)
\right].
\label{eq:app-normalized-drift}
\end{equation}

This is the finite-sample counterpart of the positive-sample attraction and
generated-sample repulsion defined in Drifting Models. The factors
\(Z_i^{+,h}\) and \(Z_i^{-,h}\) normalize the kernel-weighted mean shifts
within the positive and generated sample sets, respectively.

To obtain a local potential representation, freeze the sample positions,
kernels, and normalization factors at the current iteration. For a positive
sample \(s_\ell=y_j\), define

\begin{equation}
c_{i\ell}^{(h)}
=
\frac{k_h(x_i,y_j)}{MZ_i^{+,h}},
\end{equation}

and for a generated sample \(s_\ell=x_\ell\), define

\begin{equation}
c_{i\ell}^{(h)}
=
-\frac{k_h(x_i,x_\ell)}{NZ_i^{-,h}}.
\end{equation}

For an independent variable \(\xi\) in the trajectory-encoding space, define

\begin{equation}
U_i(\xi)
=
\frac{1}{2}
\sum_{h\in\mathcal{H}}
\sum_\ell
c_{i\ell}^{(h)}
\|\xi-s_\ell\|_2^2.
\label{eq:app-local-drift-potential}
\end{equation}

Because the coefficients and sample positions are frozen,

\begin{equation}
-\nabla_\xi U_i(\xi)
=
\sum_{h\in\mathcal{H}}
\sum_\ell
c_{i\ell}^{(h)}(s_\ell-\xi).
\end{equation}

Evaluating this expression at the current generated sample gives

\begin{equation}
-\left.
\nabla_\xi U_i(\xi)
\right|_{\xi=x_i}
=
\widehat{V}_{D,i}.
\label{eq:app-local-drift-equivalence}
\end{equation}

Thus, the local potential representation has the same normalized
attraction--repulsion structure as the Drift field. The normalization factors
are recomputed at each iteration, so this empirical field need not be the
exact gradient of one fixed global MMD energy.

For the reinforcement-learning stage, additionally freeze the critic
parameters, scene features, and normalization coefficients at the current
iteration. Let

\begin{equation}
\widehat{V}_{R,i}
=
\left.
\nabla_xR_\phi(c,x)
\right|_{x=x_i}
\end{equation}

denote the critic-derived reward field. Define the combined field

\begin{equation}
V_i
=
\alpha\widehat{V}_{D,i}
+
\beta\widehat{V}_{R,i}.
\label{eq:app-combined-field}
\end{equation}

Using the frozen local Drift potentials, define

\begin{equation}
\Omega(\theta)
=
\frac{1}{N}
\sum_{i=1}^{N}
\left[
\alpha
U_i\!\left(G_\theta(c,z_i)\right)
-
\beta
R_\phi\!\left(c,G_\theta(c,z_i)\right)
\right].
\label{eq:app-local-joint-potential}
\end{equation}

The gradient of this local objective at the current parameters
\(\bar{\theta}\) is

\begin{equation}
\left.
\nabla_\theta\Omega(\theta)
\right|_{\theta=\bar{\theta}}
=
-
\frac{1}{N}
\sum_{i=1}^{N}
J_{\bar{\theta}}(c,z_i)^{\mathsf T}
V_i.
\label{eq:app-local-joint-gradient}
\end{equation}

The practical actor loss is

\begin{equation}
\mathcal{L}_{\mathrm{actor}}
=
\frac{1}{N}
\sum_{i=1}^{N}
\left\|
x_i
-
\operatorname{stopgrad}
\left[
x_i+V_i
\right]
\right\|_2^2.
\label{eq:app-normalized-actor-loss}
\end{equation}

Since the implementation omits the factor \(1/2\), its gradient at the
current parameters satisfies

\begin{equation}
\left.
\nabla_\theta
\mathcal{L}_{\mathrm{actor}}
\right|_{\theta=\bar{\theta}}
=
2
\left.
\nabla_\theta
\Omega(\theta)
\right|_{\theta=\bar{\theta}}.
\label{eq:app-normalized-actor-equivalence}
\end{equation}

The factor of two is a constant scaling and can be absorbed into the actor
learning rate.

This correspondence is local: the Drift coefficients, critic reward, and
scene features are recomputed during training. The complete FieldDrive
training procedure should therefore be interpreted as an iterative local
field-vector optimization method rather than exact gradient descent on a
single global energy functional.

\section{Implementation and Additional Experimental Details}
\label{app:implementation-and-experiments}

\subsection{Implementation Details of Training and Direct Output}
\label{app:implementation}
The first stage uses a vocabulary of 4096 trajectories obtained by clustering training-set expert trajectories. For each training scene, vocabulary trajectories are evaluated using planning scores; 32 vocabulary trajectory slots in the expert neighborhood are selected with a validity mask and a score threshold of 0.8, and combined with GT to construct the positive-sample potential as a uniformly weighted empirical distribution. In the second stage, only GT is used as the fixed positive sample, while reward gradients are obtained from an online critic.

The critic predicts six metrics: no at-fault collisions (NC), drivable area compliance (DAC), ego progress (EP), time to collision (TTC), comfort (C), and driving direction compliance (DDC). Supervision maps intermediate values of 0.5 in NC and DDC labels to 0, leaving other labels unchanged. Following the multiplicative and additive structure of the planning score, we construct a logarithmic reward potential:
\begin{equation}
R_\phi(c,x)=\log p_{\phi,\mathrm{NC}}
+\log p_{\phi,\mathrm{DAC}}
+\log\bigl(5p_{\phi,\mathrm{TTC}}+5p_{\phi,\mathrm{EP}}+2p_{\phi,\mathrm C}\bigr).
\end{equation}
All predictions are evaluated at $(c,x)$ using stable log-sigmoid operations and lower-bound clipping. DDC participates in critic supervision and actual-feedback checks, but its default weight in this reward potential is 0. Reward gradients and the Drift field are computed in the same trajectory encoding space.

When computing the Reward Field Vector, we run the model in evaluation mode, disable dropout and drop-path in the scoring attention module, hold the conditional scene features and ego state fixed, and freeze all model parameters while differentiating only with respect to the trajectory input.

\subsection{Training Hyperparameters}
\label{app:training-hyperparameters}

FieldDrive is trained in two stages. The first stage performs imitation learning (IL), while the second stage applies reinforcement learning (RL) to optimize the generated trajectory distribution. Both stages use 85,109 training samples and generate 64 candidate trajectories per scene from 16-dimensional Gaussian noise. In the IL stage, the fixed positive set contains the ground-truth trajectory and 32 vocabulary trajectory slots selected with a validity mask and a score threshold of 0.8. In the RL stage, only the ground-truth trajectory is used as a fixed positive sample. The complete training configuration is reported in Table~\ref{tab:training-details}.

\begin{table}[!htbp]
\centering
\caption{\textbf{Training configuration.} Hyperparameters used in the imitation-learning (IL) and reinforcement-learning (RL) stages.}
\label{tab:training-details}
\begin{tabular}{lcc}
\toprule
\textbf{Parameter} & \textbf{Stage 1: IL} & \textbf{Stage 2: RL} \\
\midrule
Number of training samples & 85,109 & 85,109 \\
Global batch size & 64 & 128 \\
Gradient accumulation steps & 1 & 1 \\
Optimizer & AdamW & AdamW \\
Learning rate & $2\times10^{-4}$ & $5\times10^{-5}$ \\
Minimum learning rate & 0 & 0 \\
Scheduler update frequency & Every epoch & Every epoch \\
Weight decay & 0.01 & 0.01 \\
Candidate trajectories per scene & 64 & 64 \\
Initial noise dimension & 16 & 16 \\
Training noise distribution & $\mathcal{N}(0,I_{16})$ & $\mathcal{N}(0,I_{16})$ \\
Fixed positive samples & GT + 32 Vocabulary & GT only \\
Vocabulary trajectory score threshold & 0.8 & N/A \\
Drift kernel radii & $\{0.1,0.25,1.0\}$ & $\{0.1,0.25,1.0\}$ \\
Trajectory loss weight & 25 & 500 \\
Scorer loss weight & 1 & 1 \\
Drift Field Vector weight & 1 & 0.5 \\
Reward Field Vector weight & N/A & 0.05 \\
Transformer dropout & 0.1 & 0.1 \\
Number of scene tokens & 64 & 64 \\
\bottomrule
\end{tabular}
\end{table}

\subsection{Variant-specific Training Configurations}
\label{app:variant-training}

Because the evaluation protocols of NAVSIM v1 and NAVSIM v2 are not identical, we adjust the metric weights used to compute the Reward Field Vector for the NAVSIM v2 variant. Specifically, we include the gradient of the driving-direction-compliance (DDC) metric and set the ego-progress (EP) weight to \(1\) to avoid overly aggressive acceleration. All other training settings are identical to those used in the second-stage experiments reported in Table~\ref{tab:training-details}.

\FloatBarrier
To adapt FieldDrive to scorer-based selection, the model should retain sufficient trajectory diversity after the second-stage training so that the scorer has multiple candidates to evaluate. We therefore use the same positive-sample configuration as in the first stage, consisting of \(32\) vocabulary trajectories and one ground-truth trajectory. We set the trajectory loss weight to \(25\), the Drift Field Vector weight to \(0.01\), the Reward Field Vector weight to \(0.05\), and the learning rate to \(5\times10^{-6}\). All other settings follow the default second-stage configuration. This setting prevents excessive collapse toward a single trajectory while improving the overall quality of the generated trajectory distribution, thereby providing a stronger candidate set for scorer-based selection. The NAVSIM v2 variant and the scorer-compatible variant are initialized from the same first-stage pretrained base; they differ only in the parameter configuration used during reinforcement learning.

\subsection{Update-direction Control}
\label{app:update_direction}
To isolate the effect of the learned update direction, we compare reward-field
updates with a random-direction control. We hold the scene fixed and start both
runs from the same set of 64 trajectories. In each run, we update all 64
trajectories simultaneously at every step. At initialization and after each of
five updates, we compute the PDMS of each trajectory and average the 64 scores.

Table~\ref{tab:ab_reward_direction} shows that mean PDMS rises at every step
with reward-field updates, from 75.12 to 80.21. In the control, it falls
slightly from 75.12 to 75.09.

\begin{table}[!htbp]
\centering
\caption{\textbf{Update-direction control.} Each entry is the mean PDMS across all 64 trajectories. Step~0 shows the initial mean, and Steps~1--5 show the mean after each simultaneous update.}
\label{tab:ab_reward_direction}
\begin{tabular}{lrrrrrr}
\toprule
Update direction & Step 0 & Step 1 & Step 2 & Step 3 & Step 4 & Step 5 \\
\midrule
Reward field & 75.12 & 77.37 & 78.43 & 79.17 & 79.75 & \textbf{80.21} \\
Random direction & 75.12 & 75.11 & 75.11 & 75.10 & 75.10 & 75.09 \\
\bottomrule
\end{tabular}
\end{table}

\clearpage
\subsection{Inference Noise Ablation}
\label{app:inference-noise}

We examine how the initial noise affects trajectory quality after reinforcement learning. Table~\ref{tab:inference-noise} compares the mean PDMS of 64 trajectories generated from sampled Gaussian noise, the PDMS obtained using a single randomly sampled noise, and the PDMS of the trajectory generated from zero noise. For the 64-sample setting, we evaluate each trajectory separately and average the resulting scores.

\begin{table}[!htbp]
\centering
\caption{\textbf{Inference noise ablation.}}
\label{tab:inference-noise}
\begin{tabular}{lccc}
\toprule
Metric & 64-sample mean  & Single random sample & Zero noise \\
\midrule
PDMS $\uparrow$ & 92.13  & 92.07 & \textbf{92.14} \\
\bottomrule
\end{tabular}
\end{table}

The three settings achieve similar scores, supporting that reinforcement learning concentrates the generated trajectory distribution in high-reward regions. Zero noise improves PDMS by 0.07 points over a single random sample and closely matches the 64-sample mean. The zero noise lies at the mode of the Gaussian training-noise distribution; the higher local sampling density may lead to more frequent optimization around this input. Its slight empirical advantage motivates our use of zero noise as the default initialization for direct one-step inference.

\end{document}